\documentclass[11pt]{article}

\usepackage{acl}

\usepackage{times}
\usepackage{latexsym}
\usepackage{xcolor}
\usepackage{mdframed}
\usepackage{enumitem}
\usepackage{amsmath}

\usepackage[T1]{fontenc}

\usepackage[utf8]{inputenc}

\usepackage{microtype}

\usepackage{inconsolata}

\usepackage{graphicx}

\title{Named Entity Recognition for Saraiki with Multilingual Transformers}

\author{
\textbf{Muhammad Amin Nadim}\textsuperscript{1,4} \quad
\textbf{Usman Nawaz}\textsuperscript{2} \quad
\textbf{Raffaele di Fuccio}\textsuperscript{1} \\
\textbf{Muhammad Junaid Iqbal}\textsuperscript{3} \quad
\textbf{Emanuele Marsico}\textsuperscript{1} \\
\\
\textsuperscript{1}Pegaso Telematic University, Italy\\
\textsuperscript{2}Independent Researcher, Palermo, Italy \\
\textsuperscript{3}University of Rome Tor Vergata, Rome, Italy  \\
\textsuperscript{4}University of Foggia, Italy \\
\texttt{muhammad.nadim@unipegaso.it}
}

\begin{document}
\maketitle

\begin{abstract}
Saraiki is a low-resource Indo-Aryan language with limited computational
resources, and named entity recognition (NER) for Saraiki remains largely
underexplored. We add manual BIO entity annotations
to an existing Saraiki POS corpus while retaining its
tokenization and dataset splits. We benchmark XLM-RoBERTa-base, multilingual BERT-base
cased, and multilingual DistilBERT. Each model is fine-tuned
with subword-aware label alignment and evaluated using entity-level
precision, recall, and F1-score. Across five random seeds, XLM-RoBERTa-base achieves the highest mean test F1 of $72.67 \pm 2.25$\%, compared with $71.22 \pm 1.89$\% for multilingual BERT-base cased and $68.12 \pm 0.99$\% for multilingual DistilBERT. Entity-level analysis shows that XLM-RoBERTa-base achieves mean F1 scores of 80.85\% and 82.39\% for person and location entities, respectively. However, organization recognition remains challenging because of severe class
imbalance. Our results introduce an initial benchmark for Saraiki NER
and demonstrate the effectiveness of multilingual pretrained
Transformers for low-resource sequence labeling.
\end{abstract}

\section{Introduction}
NER also referred to as named entity tagging, is a core information extraction task at  word-level, dictionary-level and corpus-level representations \cite{nadeau2007survey} and identifies entity mentions in text and classifies them into predefined semantic categories such as person, location, organization, and other task- or domain-specific entity types \cite{li2020survey}

NER research has traditionally benefited high-resource languages, where large annotated corpora, gazetteers, pretrained models, and benchmark datasets are more widely available \cite{li2020survey}. However, low-resource NER has increasingly become an important research direction because many languages still lack sufficient annotated entity data, standardized label sets, and reusable evaluation benchmarks \cite{torge2023named}. This makes the development of Saraiki-specific NER resources important, rather than relying only on resources or models developed for related high-resource languages

Saraiki is a low resource language; also spelled Siraiki, is an Indo-Aryan language widely used in the subcontinent region and is considered one of the ancient languages of the region \cite{alam2024universal}. Saraiki is reported as the mother tongue of 28,849,579 people, approximately 28.9 million, representing 12.00\% of Pakistan's population \cite{pbs2024census}. Siraiki is written in Persio-Arabic script,like urdu language\cite{adeeba2011experiences} and also  closely related to Punjabi \cite{nawaz2026shahiemotion} and Sindhi. Despite the number of Indo-Aryan  language progress, Saraiki remains underrepresented in computational linguistics and NLP research, and the lack of annotated corpora and benchmark datasets has restricted progress on basic NLP tasks for Saraiki language.

Saraiki is under-resourced; digital texts are difficult to find, and the initial treebank has 587 annotated sentences \cite{alam2024universal}. This paper aims to adapt transformer-based models for NER in low-resource, specific annotated data and contextual representations. We address this gap by presenting a manually annotated Saraiki NER dataset using the BIO tagging scheme \cite{zhongbao2026research}

Our experiments examine how three pretrained multilingual
encoders perform on the new Saraiki NER annotations.
We fine-tune XLM-RoBERTa-base \citep{conneau2020unsupervised},
multilingual BERT-base cased \citep{devlin2019bert},
and multilingual DistilBERT \cite{sanh2019distilbert, das2025efficient} using an identical
token-classification setup.

This study makes following contributions:
\begin{itemize}
\item We present a manually annotated Saraiki NER dataset using the BIO
tagging scheme.
\item We establish benchmark results for Saraiki NER using multilingual
Transformer-based models.
\item We compare XLM-RoBERTa-base, multilingual BERT-base cased, and
multilingual DistilBERT for token-level NER.
\item We examine category-specific performance and the recognition of rare entities.
\end{itemize}

\section{Related Work}

Early NER systems relied mainly on hand-crafted linguistic rules, pattern matching, gazetteers, and finite-state extraction patterns \citep{nadeau2007survey}. The FASTUS system, for example, represented one of the early rule-based information extraction systems used in the Message Understanding Conference evaluation setting \citep{appelt1995sri}. Later NER approaches shifted toward statistical and feature-based sequence-labeling models, and then to neural architectures that learn word-level, character-level, and contextual representations for entity recognition \cite{ma2016end}. BiLSTM-CRF and BiLSTM-CNN-CRF models became influential because they combine contextual sequence modeling with structured label prediction and character-level information for handling entity boundaries and rare word form \cite{lample2016neural}. Recent NER systems have benefited greatly from pretrained language models and transformer-based encoders \citep{devlin2019bert}. BERT introduced deep bidirectional contextual representations and established a strong fine-tuning framework for token-level classification tasks  \citep{devlin2019bert}. XLM-RoBERTa extended multilingual representation learning by training on large-scale multilingual CommonCrawl data and showed strong performance on cross-lingual benchmarks, including NER \citep{conneau2020unsupervised}. DistilBERT uses knowledge distillation to obtain a smaller, faster BERT model, making it useful for comparing the trade-off between efficiency and performance in resource-constrained settings \cite{sanh2019distilbert}. These models provide practical alternatives for low-resource NER because they can transfer knowledge from large-scale pretraining to languages with limited annotated data \cite{pires2019multilingual}.

However, transformer-based NER remains challenging for low-resource languages because model performance depends heavily on the availability, quality, and representativeness of annotated datasets \citep{li2020survey,brandsen2020creating}. Low-resource languages often lack manually annotated corpora, standardized NER benchmarks, gazetteers, and sufficient coverage in pretrained masked language models \citep{subedi2024exploring}. Recent studies on low-resource NER show that multilingual models and large language models can help, but their performance is still affected by limited labeled data, script variation, tokenization quality, domain mismatch, and language-specific entity patterns \citep{radchenko2025improving}. Cross-lingual transfer can also be useful for NER, especially among related languages, but transfer is not always reliable without target-language evaluation \citep{mueller2020sources}.

NER research has also started to focus more directly on low-resource and regional languages. Torge et al. \citep{torge2023named} investigates NER for low-resource languages through language-family transfer and evaluates common entity categories such as person, organization, and location. Subedi et al. \citep{subedi2024exploring} evaluate large language models for NER and POS tagging in Nepali and report that low-resource NER remains constrained by scarce annotated datasets and limited model coverage. Radchenko and Drushchak \citep{radchenko2025improving} examine LLM-based NER for Ukrainian as a low-resource case, while Ehsan and Solorio \citep{ehsan2025enhancing} improve NER for low-resource Pakistani languages using cross-lingual data augmentation. Importantly, the Pakistani-language study covers Urdu, Shahmukhi, Sindhi, and Pashto, but not Saraiki, which shows that Saraiki remains underrepresented even within recent regional low-resource NER work \citep{ehsan2025enhancing}.

Saraiki is a low-resource Indo-Aryan language with limited computational resources and limited publicly available annotated datasets \citep{alam2023finite,alam2024universal}. Existing Saraiki NLP research has provided important foundations, including a finite-state morphological analyzer \citep{alam2023finite}, Saraiki POS/tagset and linguistic annotation work \citep{malik2023hierarchical}, a Universal Dependencies treebank \citep{alam2024universal}, a handwritten character dataset for OCR \citep{khan2024saraiki}, and lexical-semantic resources for Saraiki WordNet development \citep{nazeer2024developing}. These studies show that Saraiki language technology is developing, but most existing work focuses on morphology, POS annotation, treebanking, OCR, or lexical resources rather than benchmark-style NER. Therefore, Saraiki still lacks sufficient NER-specific annotated resources and reproducible transformer-based evaluations for entity identification and classification.

\section{Dataset}

\subsection{Data Source and Preparation}

We extend the Saraiki POS corpus
\cite{nawaz2026neural,kaleem2025saraiki} with manually annotated
named entities using the BIO tagging scheme. We preserve
the original sentences, tokenization, and predefined
training, development, and test splits. Our contribution
is the NER annotation layer and the associated benchmark
experiments; we do not use the existing POS annotations
as model inputs.

\subsection{Annotation Scheme}

We encode the manually identified entity spans with BIO labels. In this scheme, the prefix \texttt{B-} marks the beginning of an entity, the prefix \texttt{I-} marks a token inside an entity, and \texttt{O} identifies tokens outside annotated entity spans. For example, in a multi-token person name, the first token is labeled as \texttt{B-PERSON}, while the following tokens are labeled as \texttt{I-PERSON}.

The annotation scheme represents named entities using 11 token-level NER labels: \texttt{B-DATE}, \texttt{I-DATE}, \texttt{B-LOCATION}, \texttt{I-LOCATION}, \texttt{B-ORGANIZATION}, \texttt{I-ORGANIZATION}, \texttt{B-OTHER}, \texttt{I-OTHER}, \texttt{B-PERSON}, \texttt{I-PERSON}, and \texttt{O}. Each token in the dataset was assigned one of these labels. The use of BIO tagging allows the model to learn both entity boundaries and entity categories.

Three annotators, each holding an MPhil in Linguistics
and having experience in linguistic annotation, assigned
token-level BIO labels based on entity boundaries and
categories in context. Two PhD students independently
reviewed the entire annotated dataset and manually
corrected annotation errors where necessary.

\subsection{Dataset Statistics}

Table~\ref{tab:data_split} presents the sentence- and token-level statistics of the manually annotated Saraiki NER dataset. The dataset contains 2,083 sentences and 35,452 tokens in total. The training set contains 1,666 sentences and 28,377 tokens, the development set contains 208 sentences and 3,636 tokens, and the test set contains 209 sentences and 3,439 tokens.
\begin{table}[t]
\centering
\caption{Sentence- and token-level statistics of the manually annotated Saraiki NER dataset.}
\begin{tabular}{lrr}
\hline
\textbf{Split} & \textbf{Sentences} & \textbf{Tokens} \\
\hline
Train & 1,666 & 28,377 \\
Development & 208 & 3,636 \\
Test & 209 & 3,439 \\
\hline
Total & 2,083 & 35,452 \\
\hline
\end{tabular}

\label{tab:data_split}
\end{table}

Table~\ref{tab:tag_distribution} shows the distribution of NER labels in the dataset. As expected in NER, the majority of tokens are labeled as \texttt{O}, since most words in natural text are not part of named entities. Among the entity labels, person and other categories are the most frequent, while organization labels are comparatively rare. This imbalance makes organization recognition more difficult and helps explain the weak organization-level performance observed in the experimental results.

\begin{table}[t]
\centering
\caption{Distribution of token-level NER labels in the Saraiki NER dataset.}
\begin{tabular}{lr}
\hline
\textbf{NER Label} & \textbf{Count} \\
\hline
\texttt{O} & 28,969 \\
\texttt{B-PERSON} & 1,220 \\
\texttt{I-PERSON} & 1,877 \\
\texttt{B-OTHER} & 1,217 \\
\texttt{I-OTHER} & 704 \\
\texttt{B-LOCATION} & 609 \\
\texttt{I-LOCATION} & 227 \\
\texttt{B-DATE} & 369 \\
\texttt{I-DATE} & 126 \\
\texttt{B-ORGANIZATION} & 76 \\
\texttt{I-ORGANIZATION} & 58 \\
\hline
\end{tabular}

\label{tab:tag_distribution}
\end{table}

\section{Methodology}

\subsection{Task Formulation}

We formulate Saraiki NER as a token-level sequence
labeling task. Given an input sentence represented as a sequence of tokens

\begin{equation}
X = (x_1, x_2, \ldots, x_n),
\end{equation}

The objective is to predict the corresponding sequence of NER labels

\begin{equation}
Y = (y_1, y_2, \ldots, y_n),
\end{equation}

where \(x_i\) denotes the \(i\)-th input token and \(y_i\) represents its
corresponding NER label. Each label belongs to the predefined BIO label set

\begin{equation}
y_i \in \mathcal{L},
\end{equation}

where \(\mathcal{L}\) contains the BIO labels corresponding to PERSON,
LOCATION, ORGANIZATION, DATE, OTHER, and the non-entity label \texttt{O}.

\subsection{Pretrained Models}

We evaluate three multilingual pretrained Transformer encoders for Saraiki
NER: XLM-RoBERTa-base, multilingual BERT-base cased
(mBERT), and multilingual DistilBERT. The models are fine-tuned under the
same token-level classification framework to provide a consistent
comparison.

XLM-RoBERTa-base is a multilingual Transformer model trained on large-scale
multilingual text and designed to learn cross-lingual contextual
representations. Multilingual BERT (mBERT) provides multilingual
representations learned jointly across multiple languages, while
multilingual DistilBERT provides a more compact multilingual Transformer
encoder. The exact pretrained checkpoints used in the experiments are
shown in Table~\ref{tab:model_checkpoints}.

\begin{table}[t]
\centering
\caption{Pretrained model checkpoints used in the experiments.}
\small
\begin{tabular}{ll}
\hline
\textbf{Model} & \textbf{Checkpoint} \\
\hline
XLM-R & \texttt{xlm-roberta-base} \\
mBERT & \texttt{bert-base-} \\
      & \texttt{multilingual-cased} \\
mDistilBERT & \texttt{distilbert-base-} \\
            & \texttt{multilingual-cased} \\
\hline
\end{tabular}

\label{tab:model_checkpoints}
\end{table}

\subsection{Model Architecture}

The proposed NER framework follows a standard Transformer-based token
classification architecture. For an input sequence \(X\), the pretrained
Transformer encoder generates a contextual representation for each token:

\begin{equation}
H = \operatorname{Transformer}(X),
\end{equation}

where

\begin{equation}
H = (h_1, h_2, \ldots, h_n)
\end{equation}

denotes the contextual hidden representations produced by the encoder.

A dropout layer is applied to the contextual representation, followed by a
linear classification layer. For each token \(x_i\), the classification
scores are computed as

\begin{equation}
z_i = W\,\operatorname{Dropout}(h_i) + b,
\end{equation}

where \(W\) and \(b\) are trainable parameters of the classification layer.

The probability distribution over the possible NER labels is then obtained
using the softmax function:

\begin{equation}
p(y_i \mid X)
=
\operatorname{softmax}(z_i).
\end{equation}

The predicted label is selected according to the highest probability:

\begin{equation}
\hat{y}_i
=
\arg\max_{y \in \mathcal{L}}
p(y \mid X).
\end{equation}

The word-level NER annotations are aligned with the tokenized input produced
by the corresponding pretrained tokenizer. Token positions that do not
correspond to valid word-level labels are ignored during optimization and
evaluation.

\subsection{Training Objective}

The models are trained using cross-entropy loss for token classification.
For a sequence containing \(N\) valid labeled positions, the training
objective is defined as

\begin{equation}
\mathcal{L}_{\mathrm{CE}}
=
-\frac{1}{N}
\sum_{i=1}^{N}
\log p(y_i^{*} \mid X),
\end{equation}

where \(y_i^{*}\) represents the gold-standard label of the \(i\)-th token.
The model parameters are optimized by minimizing the total classification
loss:

\begin{equation}
\theta^{*}
=
\arg\min_{\theta}
\mathcal{L}_{\mathrm{CE}},
\end{equation}

where \(\theta\) represents the trainable parameters of the Transformer
encoder and token-classification layer.

\subsection{Training Configuration}

All models are fine-tuned using the same training configuration. We use the
AdamW optimizer with a learning rate of \(2\times10^{-5}\) and a batch size
of 8. Input sequences are truncated to a maximum length of 256 tokens, and
the models are trained for a maximum of 10 epochs.

Training follows a linear learning-rate schedule with warm-up over
the first 10\% of the total optimization steps. We apply dropout with probability 0.1 before classification, and gradient norms are clipped at 1.0.

Development-set entity F1 determines checkpoint selection.
We retain the checkpoint with the best development F1.
Early stopping is applied when the development F1-score does not improve for
four consecutive epochs. The selected checkpoint is then evaluated on the
held-out test set. The main training hyperparameters are summarized in
Table~\ref{tab:hyperparameters}.

\begin{table}[t]
\centering
\caption{Fine-tuning settings shared by the three NER models.}
\small
\begin{tabular}{ll}
\hline
\textbf{Hyperparameter} & \textbf{Value} \\
\hline
Batch size & 8 \\
Maximum epochs & 10 \\
Learning rate & \(2\times10^{-5}\) \\
Maximum sequence length & 256 \\
Optimizer & AdamW \\
Learning-rate scheduler & Linear \\
Warm-up ratio & 0.10 \\
Dropout & 0.10 \\
Gradient clipping & 1.0 \\
Early-stopping patience & 4 epochs \\
Loss function & Cross-entropy \\
Model selection & Dev F1 \\
\hline
\end{tabular}

\label{tab:hyperparameters}
\end{table}

Each model is trained with five random seeds: 42, 123, 456,
789, and 2026. The checkpoint with the highest development-set
entity-level F1 is selected separately for each run.

\subsection{Evaluation}

The models are evaluated using entity-level precision, recall, and F1-score
computed with the \texttt{seqeval} library. Precision measures the proportion
of predicted entities that are correctly identified and is defined as

\begin{equation}
P = \frac{TP}{TP + FP},
\end{equation}

where \(TP\) and \(FP\) represent true-positive and false-positive entity
predictions, respectively.

Recall measures the proportion of gold entities that are correctly
recognized:

\begin{equation}
R = \frac{TP}{TP + FN},
\end{equation}

where \(FN\) denotes false-negative predictions.

The F1-score is the harmonic mean of precision and recall:

\begin{equation}
F_1 =
2\frac{P \times R}{P + R}.
\end{equation}

Evaluation is performed at the entity level according to the BIO annotation
scheme. We report overall precision, recall, and F1-score for all evaluated
models. For the best-performing model, we additionally report entity-level
performance for DATE, LOCATION, ORGANIZATION, OTHER, and PERSON.

We use \texttt{seqeval}'s default CoNLL-compatible evaluation.
Overall scores are micro-averaged. Tables~\ref{tab:model_comparison}
and~\ref{tab:entity_results} report percentages as means
$\pm$ sample standard deviations across five runs.
Each metric is calculated within each run before averaging
across seeds.

\section{Results and Discussion}

\subsection{Overall Model Comparison}

Table~\ref{tab:model_comparison} presents test-set performance
across five random seeds. XLM-RoBERTa-base achieves precision
of $71.06 \pm 2.92$\%, recall of $74.38 \pm 1.86$\%,
and F1 of $72.67 \pm 2.25$\%. Multilingual BERT-base cased
achieves precision of $72.40 \pm 3.31$\%, recall of
$70.22 \pm 2.88$\%, and F1 of $71.22 \pm 1.89$\%.
Multilingual DistilBERT achieves precision of
$67.94 \pm 1.16$\%, recall of $68.32 \pm 1.66$\%,
and F1 of $68.12 \pm 0.99$\%.

XLM-RoBERTa-base achieves the highest mean recall and F1,
while mBERT achieves the highest mean precision.
XLM-RoBERTa-base exceeds mBERT and mDistilBERT by 1.45
and 4.55 mean F1 points, respectively. Statistical significance
has not been established.

\begin{table*}[!h]
\centering
\caption{Test-set entity-level micro-averaged precision, recall,
and F1-score (\%) for multilingual Transformer models on Saraiki
NER. Values are means $\pm$ sample standard deviations across
five random seeds (42, 123, 456, 789, and 2026). For each run,
the checkpoint is selected using development-set F1.
Bold indicates the highest mean in each column.}
\label{tab:model_comparison}
\small
\setlength{\tabcolsep}{6pt}
\begin{tabular}{lccc}
\hline
\textbf{Model} & \textbf{Precision} & \textbf{Recall} & \textbf{F1} \\
\hline
mDistilBERT
& $67.94 \pm 1.16$
& $68.32 \pm 1.66$
& $68.12 \pm 0.99$ \\
mBERT
& $\mathbf{72.40 \pm 3.31}$
& $70.22 \pm 2.88$
& $71.22 \pm 1.89$ \\
XLM-RoBERTa-base
& $71.06 \pm 2.92$
& $\mathbf{74.38 \pm 1.86}$
& $\mathbf{72.67 \pm 2.25}$ \\
\hline
\end{tabular}
\end{table*}

\subsection{Entity-level Performance}

Table~\ref{tab:entity_results} reports XLM-RoBERTa-base's
entity-level performance across five random seeds.
Location and person entities achieve the highest mean F1
scores, at $82.39 \pm 4.53$\% and $80.85 \pm 2.24$\%,
respectively. OTHER entities achieve $65.14 \pm 2.18$\%,
while DATE entities achieve $46.32 \pm 4.57$\%.

\begin{table*}[!h]
\centering
\caption{Per-category and aggregate entity-level test-set
performance of XLM-RoBERTa-base on Saraiki NER. Precision (P),
recall (R), and F1 are percentages, reported as means $\pm$
sample standard deviations across the same five random seeds
as Table~\ref{tab:model_comparison}. Aggregate scores are
calculated within each run before averaging across runs.
Support is the number of gold entities in the test set,
which is identical across runs and is not summed across seeds.}
\label{tab:entity_results}
\small
\setlength{\tabcolsep}{5pt}
\begin{tabular}{lcccc}
\hline
\textbf{Entity / Average} & \textbf{P} & \textbf{R}
& \textbf{F1} & \textbf{Support} \\
\hline
DATE
& $42.09 \pm 6.72$
& $52.31 \pm 5.16$
& $46.32 \pm 4.57$
& 26 \\
LOCATION
& $80.16 \pm 5.88$
& $84.81 \pm 3.10$
& $82.39 \pm 4.53$
& 79 \\
ORGANIZATION
& $5.00 \pm 11.18$
& $10.00 \pm 22.36$
& $6.67 \pm 14.91$
& 4 \\
OTHER
& $64.37 \pm 3.12$
& $66.12 \pm 3.70$
& $65.14 \pm 2.18$
& 121 \\
PERSON
& $80.22 \pm 3.74$
& $81.57 \pm 1.63$
& $80.85 \pm 2.24$
& 140 \\
\hline
Micro Avg.
& $71.06 \pm 2.92$
& $74.38 \pm 1.86$
& $72.67 \pm 2.25$
& 370 \\
Macro Avg.
& $54.37 \pm 3.57$
& $58.96 \pm 4.85$
& $56.27 \pm 3.70$
& 370 \\
Weighted Avg.
& $71.53 \pm 2.53$
& $74.38 \pm 1.86$
& $72.81 \pm 2.07$
& 370 \\
\hline
\end{tabular}
\end{table*}

\subsection{Analysis of Class Imbalance}

The results suggest that class imbalance contributes to
differences in model performance. Person and other entities
occur more frequently in the dataset, while organization
entities are rare. Location entities achieve the highest
mean F1, indicating that frequency alone does not explain
the performance differences.

Organization recognition remains the most difficult category,
with a mean F1 of $6.67 \pm 14.91$\%. Only four organization
entities occur in the test set, limiting the reliability
of this category's evaluation. Limited training examples
may also contribute to its weak performance.

The mean micro F1 of 72.67\% exceeds the mean macro F1 of
56.27\%, indicating weaker performance when all entity
categories receive equal weight. Future work should improve
rare entity recognition through additional annotation,
data augmentation, or structured decoding methods.

\section{Error Analysis}

To better understand the behavior of the best-performing model, we analyze the entity-level results of XLM-RoBERTa-base. The model achieves its highest mean F1 scores on person
and location entities, while performance is weaker on
date, other, and organization entities. This pattern is expected in a low-resource NER setting, where the amount of annotated data is limited and the distribution of entity labels is imbalanced.

The most difficult category is organization. XLM-RoBERTa-base obtains a mean organization F1 of
$6.67 \pm 14.91$\% across five random seeds. This result is likely related to the small number of organization examples in the dataset. The full dataset contains only 76 \texttt{B-ORGANIZATION} and 58 \texttt{I-ORGANIZATION} labels, making organization the least represented entity category. With such limited training evidence, the model may not learn stable contextual patterns for this class. Therefore, the organization-level result should be interpreted cautiously rather than as a definitive failure of the model architecture.

Boundary detection is another possible challenge in Saraiki NER. Many named entities may consist of multiple tokens, and the model must correctly identify both the beginning and continuation of each entity span. If the model predicts only part of a multi-token entity, or includes an extra token in the span, the prediction is counted as incorrect under entity-level evaluation. This can reduce F1-score even when the model partially identifies the correct entity.

Date expressions also remain challenging. The model obtains a mean F1 of $46.32 \pm 4.57$\% for
date entities, which is lower than its performance on
person and location entities. Date mentions may appear in different forms, including numerals, calendar expressions, and textual time expressions. This variation can make date recognition difficult when training examples are limited.

Overall, the error analysis suggests that the main challenges for Saraiki NER are low-resource training conditions, class imbalance, rare entity categories, and exact entity-boundary prediction. Future work should include more annotated examples for rare categories, especially organization entities, and may also explore methods such as data augmentation, gazetteer features, or CRF-based structured decoding.

\section{Conclusion}

In this paper, we presented a manually annotated Saraiki NER dataset and
evaluated multilingual Transformer-based models for Saraiki. The dataset
was annotated using the BIO tagging scheme and prepared for token-level
sequence labeling. We compared XLM-RoBERTa-base, multilingual BERT-base
cased, and multilingual DistilBERT under the same experimental setup.

Across five random seeds, XLM-RoBERTa-base achieves the
highest mean test F1 of $72.67 \pm 2.25$\%, compared with
$71.22 \pm 1.89$\% for multilingual BERT-base cased and
$68.12 \pm 0.99$\% for multilingual DistilBERT. Entity-level analysis further shows
that XLM-RoBERTa-base performs well on person and location entities,
while organization recognition remains difficult because of limited
examples and class imbalance.

Overall, the current work provides a preliminary baseline for Saraiki NER and 
demonstrates the effectiveness of using multilingual Transformer-based models for 
sequence labeling in low-resource environments. Future research will be dedicated 
to increasing the size of annotated data, rare entity types coverage, and 
CRF-decoding, gazetteer-based, and pretraining approaches.

\section{Limitations}

There are multiple limitations to this research. First, although the dataset is manually labeled, it is still rather small in comparison with NER datasets for high-resource languages. The smaller size of the dataset may limit the capability of the Transformer-based model to identify robust patterns for all entity categories, particularly for rare ones.

Another limitation is that the dataset is imbalanced. The great majority of tokens belong to the non-entity category, while certain categories of entities contain much fewer instances. In particular, there are not many instances of organizations. Thus, weak results for organization entities should be interpreted cautiously.

Third, our experiments evaluate Transformer-based token classification models without additional structured decoding. The current architecture predicts labels independently at each valid token position and does not explicitly model dependencies between neighboring labels. Methods such as Conditional Random Fields may help improve BIO label consistency and entity-boundary prediction.

Fourth, the experiments are based on a limited set of multilingual
pretrained models. Although XLM-RoBERTa-base, multilingual BERT-base
cased, and multilingual DistilBERT provide useful baselines, future work
should evaluate additional multilingual and language-adaptive models. Further gains may be possible through domain-adaptive pretraining, continued pretraining on Saraiki text, or multilingual transfer from related Indo-Aryan languages.

Finally, although we evaluate five random seeds, the
experiments use a single dataset split. Future work should
examine additional data splits and larger annotated corpora.
Expanding the dataset and improving coverage of rare entity
categories would make the benchmark more reliable and useful
for future Saraiki NLP research.

\section*{Ethical Statement}

This work introduces a manually annotated Saraiki NER dataset and benchmark models for research on low-resource language processing. Since NER data may contain names of people, places, and organizations, the dataset should be used responsibly and in accordance with privacy and licensing guidelines. The models may produce incorrect predictions, especially for rare or ambiguous entities, so they should be used with caution in real-world applications. Our goal is to support inclusive NLP research and the development of language technologies for Saraiki.

\section*{Data Availability}

The NER dataset and documentation will be released for non-commercial research use under the CC BY-NC 4.0 license at: \href{https://github.com/Dr-M-Amin-Nadim/Named-Entity-Recognition-for-Saraiki-with-Multilingual-Transformers}{https://github.com/Dr-M-Amin-Nadim/Named-Entity-Recognition-for-Saraiki-with-Multilingual-Transformers}.

\bibliography{custom}




\end{document}